%% file: main.tex
\documentclass[sigconf,nonacm]{acmart}

\usepackage{booktabs}
\usepackage{amsmath}
\usepackage{float}
\usepackage{nicefrac}
\usepackage{graphicx}
\usepackage{todonotes}
\usepackage{cuted}

\setcopyright{none}
\renewcommand\footnotetextcopyrightpermission[1]{}

\begin{document}

\title{Birdseye: Full 3D Rally Reconstruction from Monocular Badminton Video}

\author{Ciro Zhang}
\affiliation{%
  \institution{Harvard University}
  \city{Cambridge}
  \state{MA}
  \country{USA}}

\begin{abstract}
A single broadcast camera can leave the depth of players and the shuttle ambiguous. Birdseye reconstructs badminton rallies in court coordinates from 2D detections in one calibrated view. It estimates player joints, racket head positions, the shuttle trajectory, and hit events. An offline teacher fits geometric and motion constraints to four synchronized views, generating training targets for 1,308 rallies without manual 3D annotation. A 6.6M-parameter student learns from these targets and uses one view at inference.

On held-out CCTV matches, Birdseye achieves a point-to-ray error of 8.4\,cm across twelve body joints and 23.2\,cm for the shuttle in a second camera. The strongest corresponding baselines reach 16.1\,cm for players and 232\,cm for the shuttle. On DroneData, fine-tuning with 2D detections from two views on five separate matches reduces shuttle error from 90.9\,cm to 36.4\,cm. Birdseye features achieve 81.5\% stroke classification accuracy on BFMD, compared with 76.8\% for RGB video input under the same classifier. On 2,330 FBBench questions, zero-shot Gemini 3.8 Flash reaches 77.1\% accuracy with Birdseye coordinates supplied as text, compared with 68.7\% for video and 62.8\% for 2D detections.

Code is available at \url{https://github.com/CiroZhang/Birdseye-v2}.
\end{abstract}


\maketitle

\input{1.introduction}
\input{2.related_works}
\input{3.method}
\input{4.experiment}
\input{5.conclusion}

\newpage

\bibliographystyle{ACM-Reference-Format}
\bibliography{references}

\appendix

\input{Appendix/implementation_details}
\input{Appendix/qa}

\end{document}

%% file: 1.introduction.tex
\section{Introduction}

Badminton analysis depends on heavily spatial information, including where players move and how they perform strokes. Thus, reconstructing this information in metric 3D could support view-independent visualization, stroke recognition, and analysis of player performance and health.

A key challenge is recovering player and shuttle motion in the court coordinate frame from one camera view. Since much of the available badminton footage is recorded as a single broadcast view, depth cannot be directly recovered from image observations alone. For players, although foot positions provide a useful constraint for estimating their locations on the court, occlusion and pose errors can make these estimates oftentimes unreliable. The shuttle also presents a greater challenge as it can move freely above the court, so its image position alone does not determine its depth. Training and evaluating methods for this task is also difficult because, to our knowledge, no public badminton dataset provides metric 3D player annotations.

We address these limitations using synchronized multi-view footage. Chinese broadcaster CCTV records years of matches with four cameras: a broadcast camera, a fixed side camera, and two cameras that follow the players. However, players and the shuttle are not always visible in multiple views, making direct triangulation insufficient for reconstructing a complete rally. Thus an offline \emph{teacher} combines the available observations with geometric and motion constraints to jointly fit the shuttle trajectory, player bodies, rackets, and hit events across the four views producing 3D supervision from 1,308 rallies without manual 3D annotation. A \emph{student} then learns from these labels to reconstruct an entire rally feed-forward, without per-rally optimization, using only 2D detections from the broadcast view.

\begin{figure}[H]
    \centering
    \includegraphics[width=\columnwidth]{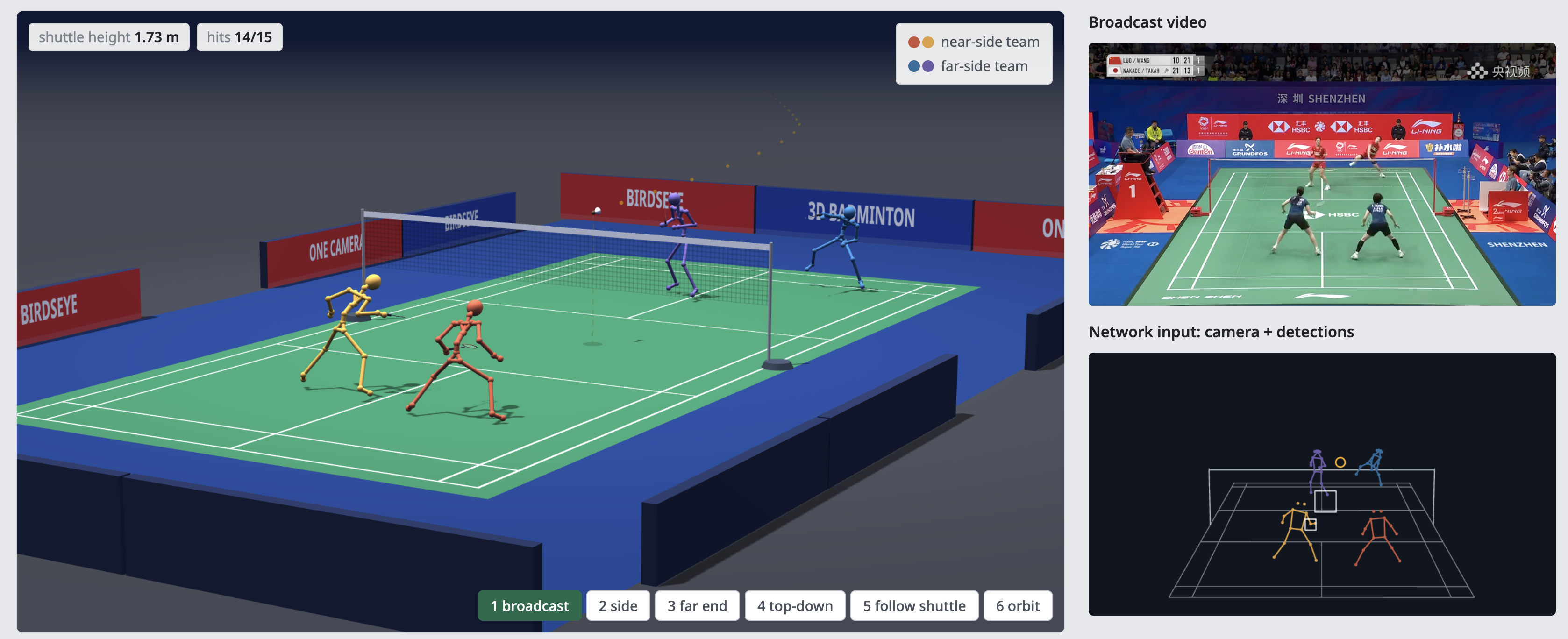}
    \caption{Birdseye reconstructs a rally in 3D (left) from 2D
    detections (bottom right) in a single broadcast view (top right).}
    \label{fig:method_overview}
\end{figure}

We present:
\textbf{(1)} \textbf{Birdseye}, a 6.6M-parameter student that reconstructs complete rallies from a single broadcast view, predicting 24 joints per player, rackets, and shuttle positions in every frame, together with hit events;
\textbf{(2)} a multi-view teacher pipeline that processes synchronized CCTV footage and generates 3D labels for player bodies, rackets, the shuttle, and hit events; and
\textbf{(3)} an evaluation of Birdseye's reconstruction through cross-view consistency on held-out matches, as well as the usefulness of its 3D representation for stroke classification and badminton video question answering on existing benchmarks.

%% file: 2.related_works.tex
\section{Related Work}
\label{sec:related}

\paragraph{3D reconstruction from monocular sports video.}
TT3D~\citep{gossard2025tt3d} reconstructs player poses and ball trajectories from monocular table tennis footage. It calibrates the camera from the table geometry to place players, locates the ball at table bounces, and estimates its velocity  by minimizing trajectory reprojection error. Similarly, Volley3D~\citep{boussouf2026volley3d} uses court geometry to locate players' feet and fits ball flights between estimated hand contacts or court bounces. Birdseye likewise uses court geometry to calibrate the camera and place detected players. But because the shuttle is small and difficult to localize at racket contact from a single view, Birdseye fits shuttle contact points only in its multi-view teacher pipeline. The student learns from those fits and directly predicts the full 3D rally state from 2D detections in a single calibrated broadcast view.

\paragraph{Human motion in world coordinates.}
Many existing general-purpose methods, including WHAM~\citep{shin2024wham}, TRAM~\citep{wang2024tram}, and GVHMR~\citep{shen2024gvhmr} reconstruct bodies using the SMPL~\citep{loper2015smpl} model while estimating their motion in world coordinates. TRAM additionally estimates camera motion using DROID-SLAM~\citep{teed2021droid}, while PhysCap~\citep{shimada2020physcap} incorporates physical constraints into monocular motion capture. Badminton broadcasts provide additional structure where the broadcast camera is fixed, and the known court geometry provides a reference frame for camera calibration and player position. Thus these properties motivate Birdseye, a compact model specialized for reconstructing player motion in court coordinates given these assumptions.

\paragraph{Shuttle detection and 3D reconstruction.}
TrackNet and its successors~\citep{huang2019tracknet,sun2020tracknetv2,chen2023tracknetv3} track fast-moving projectiles in image space with high accuracy.
But lifting these detections to 3D is challenging because a single view leaves the shuttle's depth ambiguous. MonoTrack~\citep{liu2022monotrack} divides a rally into individual shots and fits a drag-based flight model anchored at the players, while FreeTrack~\citep{freetrack2026} constrains each flight to a vertical plane through the estimated hit locations. But on real badminton footage, MonoTrack only reports reprojection error in the input view, while FreeTrack evaluates at where the shuttle lands. Birdseye instead evaluates the shuttle trajectory throughout the entire rally against detections from a held-out side view, exposing depth errors that can be hidden in the broadcast view.

\paragraph{Badminton understanding.}
ShuttleSet~\citep{wang2023shuttleset} and BFMD~\citep{ding2026bfmd} provide annotations for strokes, hits, and rally events in broadcast video, while FineBadminton's FBBench~\citep{he2025finebadminton} pairs video clips with multiple-choice questions about gameplay. Stroke classifiers such as BST~\citep{chang2026bst} and TemPose~\citep{ibh2023tempose} use 2D features such as player skeletons and shuttle tracks, while general video models such as VideoMAE~\citep{tong2022videomae} operate on video frames. Explicit 3D representations also support video question answering. Thinking with Spatial Code~\citep{chen2026spatialcode} describes 3D objects in text, while \citet{kocour2026structured3d} provide reconstructed 3D object layouts alongside video frames. To assess what Birdseye's reconstruction preserves, a lightweight classifier is trained on the reconstructed rally state for stroke recognition. For question answering, the rally state is represented as text and evaluated with fine-tuned Qwen models and zero-shot Gemini.

%% file: 3.method.tex
\section{Methods}

\input{Section3/1.overview}
\input{Section3/2.dataset}
\input{Section3/3.detections}

\input{Section3/4.teacher}
\input{Section3/5.student}

%% file: Section3/1.overview.tex
\begin{figure*}[t]
    \centering
    \includegraphics[width=\textwidth]{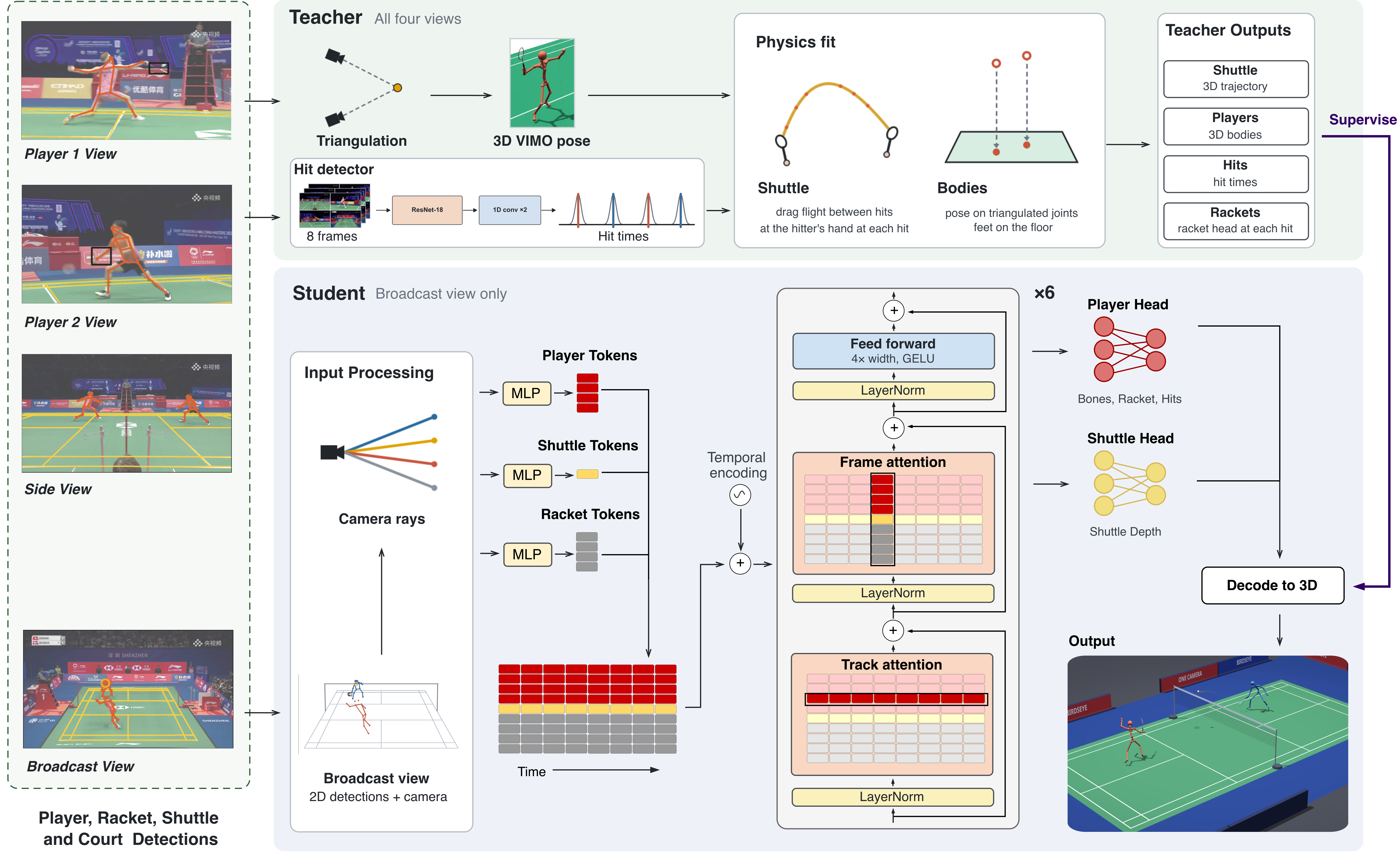}
    \caption{Overview of the training and inference pipeline.
    The multi-view teacher generates 3D supervision from synchronized
    venue footage. The student uses broadcast-view detections during
    both training and inference.}
    \label{fig:method_overview}
\end{figure*}

\subsection{Problem Setting and Overview}

Given a badminton rally filmed by a single broadcast camera, Birdseye recovers (1) the shuttle's 3D trajectory, (2) each player's 24 joint positions, (3) each racket's head position and direction, and (4) hit times. All spatial outputs share a coordinate frame aligned with a standard badminton doubles court. The $x$-axis runs across the 6.1\,m width, the $y$-axis along the 13.4\,m length, and the $z$-axis measures upward from the floor. The net lies at $y=6.7$\,m, with its top modeled at
$z=1.55$\,m.

The court markings provide a reference for calibrating the fixed camera as described in Section~\ref{sec:detections}, but each 2D detection still leaves the depth along its viewing ray ambiguous. To provide depth supervision, an offline teacher generates training targets from four synchronized views (Fig.~\ref{fig:method_overview}). The student learns from these targets and reconstructs the rally directly from 2D detections in the calibrated broadcast view.

%% file: Section3/2.dataset.tex
\subsection{CCTV Dataset}
\label{sec:data}

\begin{figure}[H]
    \centering
    \includegraphics[width=0.8\columnwidth]{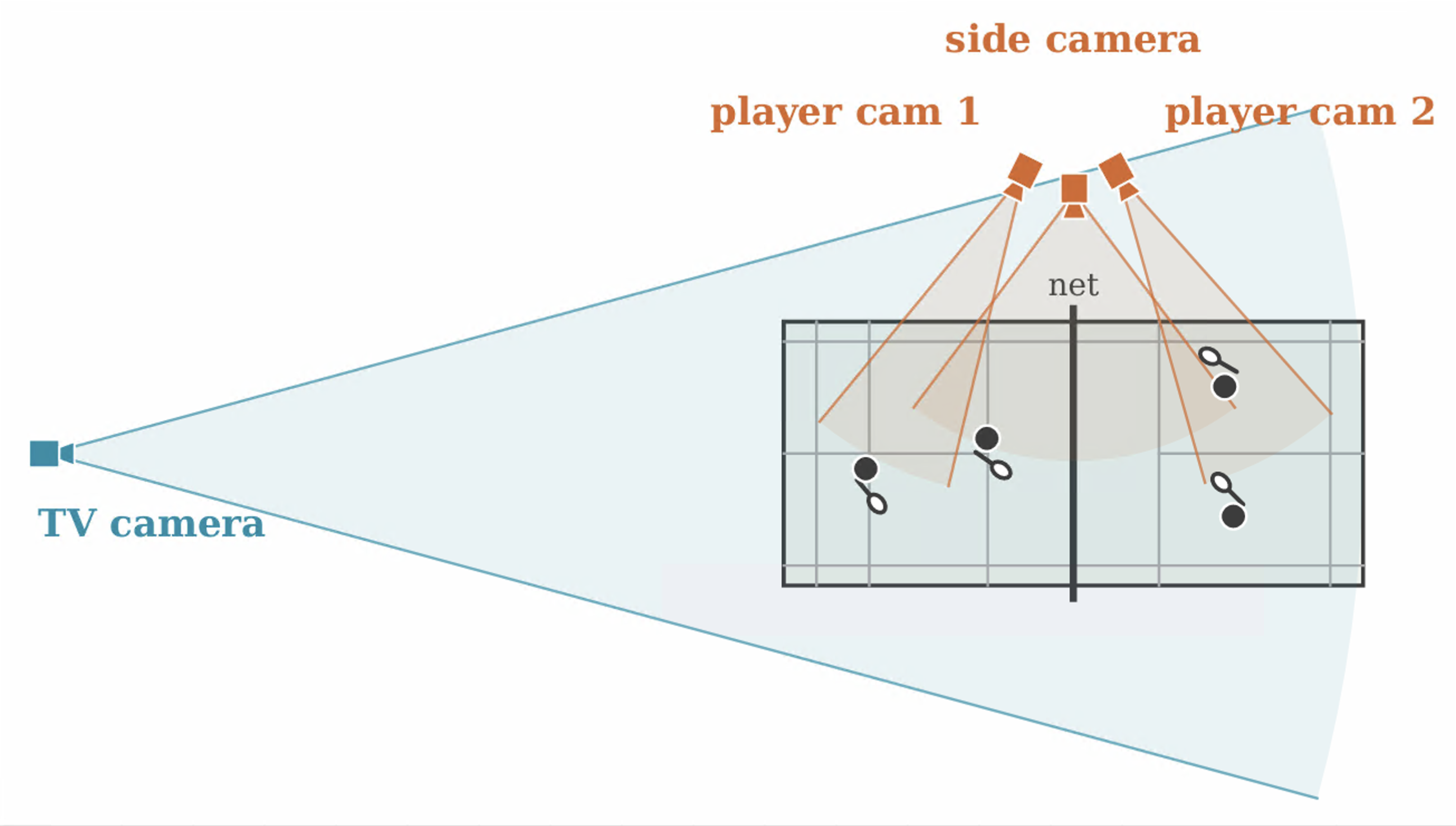}
    \caption{The four views in CCTV's multi-angle footage.}
    \label{fig:camera_setup}
\end{figure}

The dataset is drawn from CCTV's multi-angle badminton coverage, which provides four feeds of each match: the standard broadcast TV view, a fixed side view, and two player views, each facing one half of the court as shown in Fig.~\ref{fig:camera_setup}.

Approximately 12 hours of raw CCTV footage were downloaded for each of the four views. Candidate rallies are identified from intervals in which the court is visible in the broadcast feed, and the corresponding clips are extracted from all four synchronized views. This yields 1,744 rally clips totaling 5.6 hours of broadcast footage. The dataset is split by match, with 393 rallies from held-out matches reserved for testing. Of the 1,351 training rallies, 1,308 have footage from all four views and
receive teacher labels.

%% file: Section3/3.detections.tex
\subsection{2D Detection and Camera Calibration}
\label{sec:detections}

To start, all four views are processed with YOLOv8x-pose~\cite{jocher2023yolov8} to estimate 17 keypoints per person, YOLOv8x's tennis-racket detector to obtain racket bounding boxes, and TrackNetV3~\cite{chen2023tracknetv3} to locate the shuttle. After that, a cleanup step removes isolated shuttle detections and person detections that appear outside the court, such as spectators and officials.

The broadcast view for any input is calibrated with BirdsCourt~\cite{zhang2026birdscourt}, which detects the court lines and fits the camera based on it. The broadcast cameras is assumed to stay fixed throughout a recording, so each is calibrated once per recording. 

On CCTV, the side camera has nearly the same placement across every recordings and is calibrated by fitting court lines to the same court model. Each player camera has a fixed center but can pan, tilt, and zoom. Because these views rarely show enough court lines for reliable calibration, the teacher calibrates them using player keypoints, as described in Section~\ref{sec:teacher}.

%% file: Section3/4.teacher.tex
\subsection{Multi-view Teacher}
\label{sec:teacher}

\subsubsection{Triangulation, Player-Camera Calibration, and VIMO Pose Initialization}

Matching joints in the broadcast and side views are triangulated to initialize player positions and provide landmarks for calibrating the close-up cameras. Each close-up camera has one center $\mathbf{o}$ per recording. Its rotation $R_t$ and focal length $f_t$ are fitted per frame by aligning the projected joints $\mathbf{X}_{t,j}$ with the detected keypoints $\mathbf{k}_{t,j}$:

\begin{equation}
  (R_t,f_t) = \operatorname*{arg\,min}_{R,f}
  \sum_j \rho\!\left(
    \lVert \pi(f,R(\mathbf{X}_{t,j}-\mathbf{o}))-\mathbf{k}_{t,j}\rVert
  \right),
  \label{eq:pcam}
\end{equation}
where $\pi$ is the pinhole projection and $\rho$ is a robust penalty. 

The close-up player views provide more detail for VIMO pose estimation~\cite{wang2024tram} and YOLO racket detection, so the
broadcast view is used only when the corresponding detection is missing from the close-up view. To initialize the 3D poses, the teacher replaces VIMO's camera estimate with the calibrated camera and transforms the poses into court coordinates. The resulting pelvis-relative joints $\mathbf{q}_{t,j}$ define the articulation held fixed during the subsequent body fit. The same calibration back-projects racket detections into rays into the court frame.

Shuttle detections from TrackNetV3~\cite{chen2023tracknetv3} are triangulated as well from the broadcast and side views when both detect the shuttle. If the side view misses it, a close-up detection can be paired with the broadcast detection. When only one view detects the shuttle, its depth is estimated as part of the physics fit described in Section~\ref{sec:physics-fit}.

\subsubsection{Hit Detection}

The detector takes eight synchronized frames from each of the four views. At each time step, the side view, two player views, and broadcast view are tiled in a $2\times2$ grid, with each view at $256\times144$ pixels. A shared ImageNet-pretrained ResNet-18 encodes each view, and the four feature vectors are concatenated per frame and passed through temporal convolutions. Two heads predict whether the center frame contains a hit and, if so, which side hit the shuttle.

About 2,600 initial hit labels are obtained from abrupt changes in the motion of the triangulated shuttle. But this can miss hits when the shuttle cannot be triangulated around contact, so the detector is fine-tuned in rounds. In each round, a candidate becomes a training label for the next round if its predicted hit probability is $p \geq 0.85$, or if $p \geq 0.5$ and the audio corroborates the hit. The final detector averages the predictions of the models from the last two labeling rounds. On a held-out test set of 147 manually annotated hits, the ensemble recovers 142 hits (97\% recall).

\subsubsection{Physics Fit}
\label{sec:physics-fit}

Triangulation initializes player and shuttle positions, but missing views can leave gaps and noisy detections can cause frame-to-frame jitter. The teacher refines these estimates using the available views and physical constraints. Appendix~\ref{app:physics-fit} gives the fitting objectives and optimization details.

The teacher shifts each VIMO skeleton as a whole to align its joints with YOLOv8 detections across available views, keeps planted feet near the floor, and penalizes abrupt changes in pelvis velocity to reduce jitter.

For the shuttle, detected hits divide the rally into flights governed by gravity and quadratic drag. The teacher estimates each flight’s starting position and velocity from available detections, then predicts the shuttle’s position when it is out of view. The fit also penalizes impossible evens such as going through the net tape or positions below the court floor.

For rackets, the teacher models it as a rigid stick held in the player's hand. It fits a smooth direction track to the available racket detections, uses the forearm as a reference during occlusion, and encourages the racket head to meet the fitted shuttle position at each hit.

%% file: Section3/5.student.tex
\subsection{Broadcast-only Student}
\label{sec:student}

The final Birdseye is a 6.6M-parameter model that reconstructs the players, their rackets, the shuttle trajectory, and hit events from 2D detections in a single calibrated broadcast view.

\subsubsection{Input Processing}

Each 2D detection defines a ray $\mathbf{o}+\lambda\mathbf{d}$ in court coordinates, where $\mathbf{o}$ is the camera center and $\mathbf{d}$ is the unit viewing direction. For each player, the ray through the midpoint of the ankles intersects the floor at $\mathbf{f}_t$. Each joint ray is then intersected with a vertical plane through $\mathbf{f}_t$ facing the camera which gives an initial planar pose:

\begin{equation}
  \mathbf{X}^{0}_{t,j} = \mathbf{o} + \lambda_{t,j}\mathbf{d}_{t,j},
  \qquad
  \lambda_{t,j} =
  \frac{\mathbf{n}_t^{\top}(\mathbf{f}_t-\mathbf{o})}
       {\mathbf{n}_t^{\top}\mathbf{d}_{t,j}},
  \label{eq:flat}
\end{equation}

where $\mathbf{n}_t$ is the horizontal direction from the camera to the player. 

\subsubsection{Model Tokens} Each frame contains nine tokens given to the model:
\begin{itemize}
  \item \textbf{Four player tokens:} containing the 17 initial joint positions $\mathbf{X}^{0}_{t,j}$, their detection confidences, the floor intersection $\mathbf{f}_t$, the viewing direction, and the camera center.
  \item \textbf{One shuttle token:} the shuttle ray, its change over time, the detection indicator, and the camera center, .
  \item \textbf{Four racket tokens:} containing the ray through each racket box, its size, and its detection confidence.
\end{itemize}

The motivation for representing detections as rays in court coordinates is to allow the same input representation to be used with other calibrated views other then the CCTV setup, such as the oblique drone view in Table~\ref{tab:rally}.

\subsubsection{Model Architecture} Type-specific MLPs embed each tokens, then add the sinusoidal time encodings and pass through six pre-norm transformer blocks of width 256 with eight attention heads. For window features $Z\in\mathbb{R}^{T\times9\times256}$, each block applies
\begin{equation}
  Z \leftarrow Z + \mathrm{Attn}_{\text{time}}(Z),\quad
  Z \leftarrow Z + \mathrm{Attn}_{\text{token}}(Z),\quad
  Z \leftarrow Z + \mathrm{FFN}(Z).
  \label{eq:block}
\end{equation}
Temporal attention operates across frames for each token, followed by token attention operates across the nine tokens within each frame.

The network is trained on 160-frame windows and at inference, it uses the same window length with a stride of 80 frames. Predictions from windows that contain frame $t$ are blended, with greater weight given to predictions nearer the center of a window:
\begin{equation}
  y_t = \frac{\sum_{w\ni t} a_w(t)y_t^{(w)}}{\sum_{w\ni t} a_w(t)},
  \qquad
  a_w(t) = 1-\frac{|t-\bar t_w|}{80},
  \label{eq:blend}
\end{equation}
where $\bar t_w$ is the center of window $w$.

\subsubsection{Outputs}

\paragraph{Bodies.}
For each player, the network outputs one set of bone lengths per window, together with a pelvis position and 12 bone directions per frame. The directions are predicted as offsets from the initial planar pose and the forward kinematics gives the skeleton:
\begin{equation}
  \mathbf{B}_{t,b}
  = \mathbf{B}_{t,\mathrm{par}(b)}
    + \ell_b\hat{\mathbf{u}}_{t,b},
  \qquad
  \mathbf{B}_{t,\text{pelvis}}=\mathbf{r}_t,
  \label{eq:fk}
\end{equation}
where $\ell_b$ and $\hat{\mathbf{u}}_{t,b}$ are the length and unit direction of bone $b$. Each of the 24 SMPL joints is placed on this skeleton with a learned offset of at most 0.3\,m. Where the player joints, rohands, and rackets share the same skeleton.

\paragraph{Rackets.}
The network selects each player's racket hand once per rally, using votes from the racket detections as a cue. It outputs the
racket direction relative to the forearm and places the racket head 0.47\,m from the hand along that direction.

\paragraph{Shuttle and hits.}
The network predicts the shuttle's 3D position and velocity at each frame, along with a hit probability $h_{t,p}$ for each player $p$. Where hits are decoded from local maxima above a probability of 0.5:

\begin{equation}
  \hat H =
  \Big\{(t,p) : h_{t,p}\geq 0.5,\;\;
  h_{t,p}=\max_{|t'-t|<8,\;p'} h_{t',p'}\Big\}.
  \label{eq:student-hits}
\end{equation}

\subsubsection{Training Objective}

The training objective combines agreement with 2D detections, physical plausibility, and all available labels from the teacher:

\begin{equation}
  \mathcal{L} = \mathcal{L}_{\text{det}} + \mathcal{L}_{\text{phys}} + \mathcal{L}_{\text{teach}}
  \label{eq:student-loss}
\end{equation}
The detailed loss weights are listed in Appendix~\ref{app:loss}.

\paragraph{Agreement with detections.}
During training, the predicted joints $\mathbf{J}_{t,p,j}$, shuttle positions $\mathbf{s}_t$, and racket-head positions $\mathbf{r}_{t,p}$ are projected into the broadcast and side views. The detection loss compares these projections with the corresponding 2D detections in each view $v\in\{\text{TV},\text{side}\}$:
\begin{equation}
\begin{aligned}
  \mathcal{L}_{\text{det}} = {}&
  \sum_{v,t} \lambda_s^v\,
  \rho\!\left(\Pi_v(\mathbf{s}_t)-\mathbf{d}_t^v\right) + \sum_{v,t,p} \lambda_r^v\,
  \rho\!\left(\Pi_v(\mathbf{r}_{t,p})-\mathbf{b}_{t,p}^v\right) \\
  &+ \sum_{v,t,p,j} \lambda_J^v c_{t,p,j}^v\,
  \rho\!\left(\Pi_v(\mathbf{J}_{t,p,j})-\mathbf{k}_{t,p,j}^v\right)
\end{aligned}
\label{eq:loss-det}
\end{equation}
Here $\Pi_v$ is the projection into view $v$, and $\rho$ is a Huber penalty. In each view, $\mathbf{d}_t^v$ is the shuttle detection, $\mathbf{b}_{t,p}^v$ is the center of the racket box assigned to player $p$ and $\mathbf{k}_{t,p,j}^v$ is each YOLOv8 joint detection with confidence $c_{t,p,j}^v$. 

\paragraph{Agreement with physics.}

The physics loss has two parts. The first constrains shuttle flight, while the second regularizes player and racket motion and applies floor penalties. Both requires no labels.

\begin{equation}
  \mathcal{L}_{\text{phys}} =
  \mathcal{L}_{\text{phys}}^{\text{shuttle}}
  + \mathcal{L}_{\text{phys}}^{\text{body}} 
  \label{eq:loss-phys}
\end{equation} 

Between hits, the shuttle's predicted velocity $\mathbf{v}_t$ should change according to gravity and air drag. So the dynamics loss penalizes deviations from this motion and is down-weighted at predicted hits to allow abrupt changes in velocity at racket contact.

\begin{equation}
\begin{aligned}
  \mathcal{L}_{\text{phys}}^{\text{shuttle}} = {}&
  \lambda_{\text{dyn}}\sum_t (1-h_t)
  \big\lVert \mathbf{v}_{t+1}-\mathbf{v}_t
    -\Delta t\big(\mathbf{g}+\mathbf{a}_{\text{drag}}(\mathbf{v}_t)\big)
  \big\rVert \\
  &+ \lambda_{\text{kin}}\sum_t
  \big\lVert \mathbf{s}_{t+1}-\mathbf{s}_t-\Delta t\,\mathbf{v}_t
  \big\rVert + \lambda_h\sum_t h_t \\ &+ \lambda_{\text{sf}}\sum_t\big[-s_{t,z}\big]_+
\end{aligned}
\label{eq:loss-phys-shuttle}
\end{equation}

Here $h_t$ is the predicted hit probability at frame $t$, and $\mathbf{a}_{\text{drag}}$ is the learned drag acceleration. The second term makes the predicted velocity consistent with the change in position. The third discourages spurious hits, while the last penalizes shuttle positions below the court surface, with $[x]_+=\max(x,0)$.

The body loss encourages players to follow gravity during jumps, reduces jitter in the joints and rackets, and also penalizes predictions below the court surface. 

\begin{equation}
\begin{aligned}
  \mathcal{L}_{\text{phys}}^{\text{body}} = {}&
  \lambda_{\text{sup}}\sum_{t,p}\Big[
    a_{t,p}\,\phi_{2}\big(\lVert\ddot{\mathbf{r}}_{t,p}-\mathbf{g}\rVert\big)
    + \epsilon\,\phi_{20}\big(\lVert\ddot{\mathbf{r}}_{t,p}-\mathbf{g}\rVert\big)
  \Big] \\
  &+ \lambda_{\text{floor}}\sum_{t,p}\Big[
    \sum_{a\in\text{ankles}}\big[z_{\text{ank}}-z_{t,p,a}\big]_+
    + \sum_j\big[-z_{t,p,j}\big]_+
  \Big] \\
  &+ \lambda_{\text{rk}}\sum_{t,p}
      \phi_{20}\big(\lVert\ddot{\mathbf{u}}_{t,p}\rVert\big)
    + \lambda_{\text{eff}}\sum_{t,p,j}
      \phi_{5}\big(\lVert\ddot{\mathbf{J}}_{t,p,j}\rVert\big).
\end{aligned}
\label{eq:loss-phys-body}
\end{equation}

The support weight $a_{t,p}$ increases when both ankles are off the floor, encouraging the pelvis to accelerate according to gravity. The weaker term weighted by $\epsilon$ discourages large deviations throughout the rally. The floor term penalizes ankles below $z_{\text{ank}}$ and joints below the court surface. The last two terms reduce temporal jitter by penalizing sudden acceleration in the racket direction $\mathbf{u}_{t,p}$ and joint positions $\mathbf{J}_{t,p,j}$. The pseudo-Huber penalty $\phi_c(x)=\sqrt{x^2+c^2}-c$ grows approximately linearly for large residuals, limiting the penalty on fast swings and jumps.

\paragraph{Agreement with the teacher.}
The student uses all available teacher labels. For the shuttle, the loss matches positions as well as their first and second temporal differences to supervise velocity and acceleration.

\begin{equation}
\begin{aligned}
  \mathcal{L}_{\text{teach}} = {}&
  \sum_t \Big[ \lambda_T\,\rho(\mathbf{s}_t-\mathbf{s}^T_t)  + \lambda_\Delta\big(
    \rho(\Delta\mathbf{s}_t-\Delta\mathbf{s}^T_t)+ \rho(\Delta^2\mathbf{s}_t-\Delta^2\mathbf{s}^T_t)
    \big)\Big] \\
  &+ \lambda_J\,\mathcal{L}_{\text{body}}(\mathbf{J},\mathbf{J}^T) + \lambda_u\sum_{t,p}
    \big(1-\mathbf{u}_{t,p}\cdot\mathbf{u}^T_{t,p}\big) \\
  &+ \lambda_{\text{hit}}\,\mathrm{BCE}(h,h^T)
  + \lambda_c\,\mathcal{L}_{\text{contact}} .
\end{aligned}
\label{eq:loss-teach}
\end{equation}
The body term matches joints in court coordinates for player placement and relative to the pelvis for articulation. It also matches bone directions, bone lengths, and foot velocities. The racket term aligns the predicted and teacher unit vectors $\mathbf{u}_{t,p}$ and $\mathbf{u}^T_{t,p}$, which point from the grip to the racket head. Binary cross-entropy supervises hit probabilities using the teacher's framewise hit labels. At each teacher-labeled hit, the contact term brings the hitter's predicted racket head toward the teacher's shuttle position.

\paragraph{Training schedule and virtual cameras.}
The student is trained on a single desktop with an NVIDIA GeForce RTX~5080 GPU and an AMD Ryzen~9 7900X CPU. The network is first trained for 20,000 steps using the detection loss, physics losses, teacher labels for shuttle positions and hits, plus a weak VIMO bone-direction target from the broadcast view. Three further stages of 4,000 steps each use a lower learning rate and add teacher supervision for body pose, racket direction, shuttle motion, and racket contact, along with virtual-camera augmentation. The VIMO bone-direction target is removed in these stages.

The CCTV rallies share a fixed broadcast-camera setup, so virtual cameras expose the student to a wider range of training viewpoints. When augmentation is active, half of the teacher-labeled rallies in each batch are assigned randomly placed virtual cameras. Camera azimuths range from $-75^\circ$ to $75^\circ$, distances from the court range from 8 to 26\,m, and heights range from 2.5 to 9\,m. Synthetic detections are generated by projecting the teacher labels into the virtual camera $v$ and adding detector-like noise:

\begin{equation}
  \tilde{\mathbf{k}}_{t,p,j}
= \Pi_v(\mathbf{J}^T_{t,p,j})+\boldsymbol{\epsilon}_{t,p,j},
  \qquad
  \tilde{\mathbf{d}}_t
    = \Pi_v(\mathbf{s}^T_t)+\boldsymbol{\epsilon}_t .
  \label{eq:vcam}
\end{equation}

Synthetic detections are masked wherever the corresponding real detections are missing. So the teacher targets stay in court coordinates, while the detection loss uses $\Pi_v$ in place of $\Pi_{\text{TV}}$ for these examples (Eq.~\eqref{eq:loss-det}).

%% file: 4.experiment.tex
\section{Experiments}

Experiments use the same desktop as student training, except for
the TRAM and GVHMR baselines and Qwen fine-tuning, which use one
NVIDIA H100 or L40S GPU per run. Gemini is evaluated through an API.

\input{Section4/1.rally_reconstruction}
\input{Section4/2.stroke_classification}
\input{Section4/3.video_qa}
\input{Section4/4.ablation}

%% file: Section4/1.rally_reconstruction.tex
\begin{figure*}[!t]
  \centering
  \includegraphics[width=\textwidth]{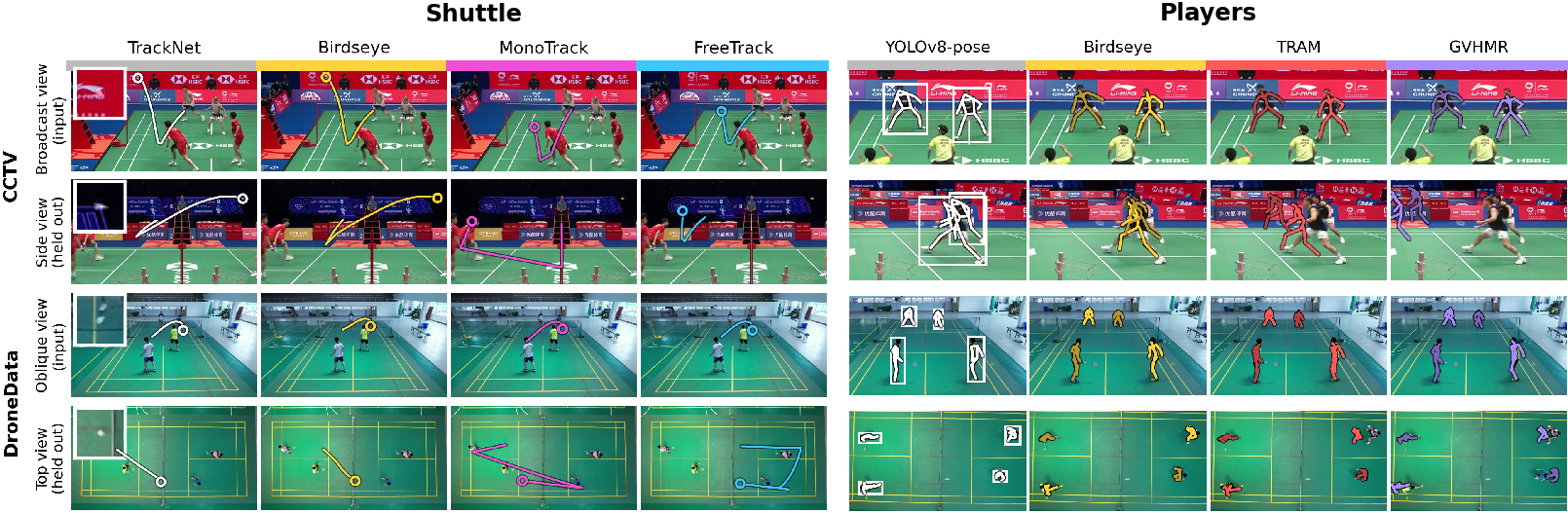}
    \caption{Cross-view reprojection of shuttle trajectories (left) and player poses (right). The first column in each panel shows the 2D detections. The CCTV side view and the DroneData top view are held out at inference.}
  \label{fig:reproj}
\end{figure*}

\subsection{3D Rally Reconstruction}
\label{sec:exp-rally}

Reconstructions are evaluated against detections in another view withheld at inference. CCTV uses the broadcast view as input and the side view as reference (393 rallies from held-out matches) while the DroneData~\cite{ding2023drone} uses the oblique and top views,
respectively (288 rallies). 

The error for a predicted point $\mathbf{X}_t$ is its perpendicular distance to the reference detection's ray, with origin $\mathbf{o}$ and unit direction $\mathbf{d}_t$:

\begin{equation}
  e_t = \big\lVert
    (\mathbf{I}-\mathbf{d}_t\mathbf{d}_t^{\top})
    (\mathbf{X}_t-\mathbf{o})
  \big\rVert .
  \label{eq:ray-error}
\end{equation}

Errors are summarized by the median within each rally and then across rallies, with 95\% bootstrap intervals over rallies. Player, shuttle, and racket errors use YOLOv8-pose keypoints, TrackNet detections, and YOLOv8 racket box centers, respectively. Player error is taken over twelve body joints (shoulders, elbows, wrists, hips, knees, and ankles), each compared with its predicted 3D joint. The shuttle prediction is the shuttle position, and the racket prediction is a point 0.38\,m from the hand along the predicted racket shaft. Players and rackets are matched to their references one-to-one in each frame, and matches beyond 2.5\,m for players and 1\,m for rackets are discarded. Coverage measures the fraction of reference detections with a match and for the shuttle, it is the fraction of frames at which a method predicts a position.

\paragraph{Baselines.}
TRAM~\cite{wang2024tram} uses our tracked player boxes and calibrated focal length. GVHMR~\cite{shen2024gvhmr} runs in static-camera mode with the calibrated intrinsics and uses its own tracker and ViTPose keypoints. Both methods' camera-frame joints $\mathbf{X}$ are mapped to court coordinates for scoring using the calibrated extrinsics, $R^{\top}(\mathbf{X}-\mathbf{t})$.

To also measure the effect of the court-floor constraint used in our teacher's body fit, we report TRAM with floor alignment. At frames with stationary 2D ankle detections in the input view, the TRAM skeleton is translated so that its ankle midpoint lies on the court where the camera sees it, with the lower ankle 12\,cm above the floor. Translations are interpolated between these frames, and the pose is left unchanged.

MonoTrack~\cite{liu2022monotrack} and FreeTrack~\cite{freetrack2026} use the same TrackNet detections and calibration as Birdseye. Both use the same hit times, detected from the input view alone. Candidates are local maxima where the 2D shuttle track turns by more than $30^\circ$. A candidate is retained if it is within 50 pixels of a player's racket-reach region estimated from YOLOv8-pose keypoints and no single gravity-and-drag flight explains the track on both sides. If the first hit is detected late, the first track frame is used as a flight start. On DroneData, segments that a single flight cannot explain are split further.

\paragraph{DroneData finetuning.}
Starting from the CCTV checkpoint, the student is finetuned for another 4,000 steps on a mix of CCTV training rallies and five DroneData matches separate from the 288 test rallies. For DroneData, the oblique view supplies the input and the top view replaces the CCTV side view in the detection loss (Eq.~\eqref{eq:loss-det}). DroneData supervision consists of 2D detections and physics losses, while the CCTV rallies retain their teacher labels. At test time, the student uses only the oblique view.

\input{Section4/tables/ralley_table}

\paragraph{Results.}

On CCTV, Birdseye achieves player, shuttle, and racket errors of 8.4, 23.2, and 21.0\,cm, respectively. TRAM and GVHMR reach 62.7 and 150.9\,cm on players with about 100 times as many parameters, and the shuttle baselines range from 232 to 246\,cm while taking 26 to 44 times longer to run (Table~\ref{tab:rally}). Floor alignment reduces TRAM's player error to 16.1\,cm on CCTV and 17.4\,cm on DroneData, so the court floor accounts for most of the gap, but Birdseye remains more accurate on CCTV and is comparable on DroneData. On DroneData, the CCTV-trained model achieves 15.5, 90.9, and 25.6\,cm, with full shuttle coverage on both datasets. Fine-tuning on five separate DroneData matches reduces playerm shuttle and racket errors to 14.3, 36.4 and 19.0\,cm. Figure~\ref{fig:reproj} also shows that placement and trajectory errors that are hard to see in the input view become apparent in the held-out views.

%% file: Section4/tables/ralley_table.tex
\begin{table}[H]
\caption{Cross-view reconstruction on CCTV and DroneData. Errors are
in cm ($\pm$ half the 95\% bootstrap interval width). Cov.\ denotes
coverage. Player error is averaged over twelve body joints. Params and
Runtime cover the reconstruction stage after 2D detection. Runtime is in
seconds per minute of CCTV video.}
  \label{tab:rally}
  \centering
  \footnotesize
  \setlength{\tabcolsep}{3pt}

  \textbf{(a) Player reconstruction}\par\smallskip
  \begin{tabular*}{\linewidth}{@{\extracolsep{\fill}}lccccc@{}}
    \toprule
    & & \multicolumn{2}{c}{CCTV} & \multicolumn{2}{c}{DroneData} \\
    \cmidrule(lr){3-4}\cmidrule(lr){5-6}
    Method & Params & Player & Cov. & Player & Cov. \\
    \midrule
    GVHMR~\cite{shen2024gvhmr} & 718M
      & $150.9\pm4.4$ & 0.69 & $33.6\pm1.4$ & 0.99 \\
    TRAM~\cite{wang2024tram} & 698M
      & $62.7\pm2.9$ & 0.85 & $32.0\pm0.9$ & 0.99 \\
    TRAM + floor-aligned & 698M
      & $16.1\pm0.4$ & 0.86 & $17.4\pm0.3$ & 0.99 \\
    \midrule
    Birdseye, zero-shot & 6.6M
      & $\boldsymbol{8.4\pm0.1}$ & 0.93
      & $15.5\pm0.4$ & 0.99 \\
    Birdseye + DroneData & 6.6M
      & $8.5\pm0.1$ & 0.93
      & $\boldsymbol{14.3\pm0.3}$ & 0.99 \\
    \bottomrule
  \end{tabular*}\par\medskip

  \textbf{(b) Shuttle reconstruction}\par\smallskip
  \begin{tabular*}{\linewidth}{@{\extracolsep{\fill}}lccccc@{}}
    \toprule
    & & \multicolumn{2}{c}{CCTV} & \multicolumn{2}{c}{DroneData} \\
    \cmidrule(lr){3-4}\cmidrule(lr){5-6}
    Method & Runtime & Shuttle & Cov. & Shuttle & Cov. \\
    \midrule
    MonoTrack~\cite{liu2022monotrack} & 87.3
      & $246\pm14$ & 0.76 & $133\pm8$ & 0.76 \\
    FreeTrack~\cite{freetrack2026} & 51.8
      & $232\pm16$ & 0.77 & $159\pm13$ & 0.76 \\
    \midrule
    Birdseye, zero-shot & 2.0
      & $23.2\pm1.2$ & 1.00 & $90.9\pm5.3$ & 1.00 \\
    Birdseye + DroneData & 2.0
      & $\boldsymbol{22.8\pm1.3}$ & 1.00
      & $\boldsymbol{36.4\pm2.1}$ & 1.00 \\
    \bottomrule
  \end{tabular*}\par\medskip

  \textbf{(c) Racket reconstruction}\par\smallskip
  \begin{tabular*}{\linewidth}{@{\extracolsep{\fill}}lccccc@{}}
    \toprule
    & & \multicolumn{2}{c}{CCTV} & \multicolumn{2}{c}{DroneData} \\
    \cmidrule(lr){3-4}\cmidrule(lr){5-6}
    Method &  & Racket & Cov. & Racket & Cov. \\
    \midrule
    Birdseye, zero-shot & 
      & $21.0\pm0.4$ & 0.82 & $25.6\pm0.7$ & 0.85 \\
    Birdseye + DroneData & 
      & $\boldsymbol{20.8\pm0.3}$ & 0.82
      & $\boldsymbol{19.0\pm0.4}$ & 0.86 \\
    \bottomrule
  \end{tabular*}
\end{table}

%% file: Section4/2.stroke_classification.tex
\subsection{Stroke Classification}
\label{sec:exp-stroke}

Stroke classification is done to tests whether Birdseye's 3D representation preserves or improves stroke cues. BFMD~\cite{ding2026bfmd} (12 stroke types) and FineBadminton-20K~\cite{he2025finebadminton} (11 stroke types) are split independently by match. For each dataset, matches are shuffled with seed~0, and approximately one fifth are held out for testing. The same rule is applied to the remaining matches to form the validation set, with the rest used for training. The final  training, validation, and test sets contain 7,003, 2,053, and 1,863 labeled hits for BFMD, and 7,736, 2,007, and 2,907 for FineBadminton-20K, respectively.

To compare the different input representations, the same four-layer transformer architecture (width 192) is trained separately on RGB, 2D detections, and reconstructed 3D inputs, using 65-frame windows centered on each hit. A small CNN encodes each $128\times128$ RGB frame, while linear layers encode the 2D and 3D inputs.

For baseline comparisons, VideoMAE-B~\cite{tong2022videomae} is fine-tuned from Kinetics-400 weights using 16 RGB frames at $224\times224$, while the badminton-specific baselines like BST, BST-CG-AP~\cite{chang2026bst}, and TemPose~\cite{ibh2023tempose} are trained from scratch using their own methods.

\input{Section4/tables/stroke_table}

\paragraph{Results.}
On BFMD, Birdseye reaches 81.5\% accuracy and 74.8 macro-F1, outperforming the 2D and RGB inputs under the same classifier. It also outperforms VideoMAE-B on both metrics with 1.9M versus 86.2M trainable classification parameters. BST-CG-AP reaches 81.3\% accuracy and achieves the highest macro-F1 at 75.2. On FineBadminton-20K, Birdseye reaches 82.1\% accuracy and 80.0 macro-F1, outperforming VIMO and the published stroke classifiers. Both scores are within one point of the 2D input, which reaches 82.8\% accuracy and 80.2 macro-F1.

%% file: Section4/tables/stroke_table.tex
\begin{table}[H]
  \caption{Stroke classification on held-out matches. Scores are
  mean $\pm$ standard deviation across three seeds. Bold marks the
  highest mean per column. Params counts trainable parameters.
  The 2D input uses YOLOv8-pose and TrackNet.}
  \label{tab:stroke}
  \centering
  \footnotesize
  \setlength{\tabcolsep}{2pt}
  \begin{tabular*}{\linewidth}{@{\extracolsep{\fill}}lrcccc@{}}
    \toprule
    & & \multicolumn{2}{c}{BFMD}
      & \multicolumn{2}{c}{FineBadminton-20K} \\
    \cmidrule(lr){3-4}\cmidrule(lr){5-6}
    Model or input & Params & Acc. & Macro-F1 & Acc. & Macro-F1 \\
    \midrule
    \multicolumn{6}{@{}l}{\emph{Fine-tuned video model (RGB)}} \\
    VideoMAE-B~\cite{tong2022videomae}
      & 86.2M & 77.9$\pm$1.1 & 67.2$\pm$2.3
      & 66.5$\pm$1.1 & 60.4$\pm$1.7 \\
    \midrule
    \multicolumn{6}{@{}l}{\emph{Badminton stroke classifiers (2D detections)}} \\
    BST~\cite{chang2026bst}
      & 1.8M & 80.8$\pm$1.2 & 74.6$\pm$2.8
      & 80.2$\pm$0.8 & 77.3$\pm$1.1 \\
    BST-CG-AP~\cite{chang2026bst}
      & 1.8M & 81.3$\pm$1.3 & \textbf{75.2}$\pm$2.1
      & 80.6$\pm$0.4 & 77.2$\pm$0.9 \\
    TemPose~\cite{ibh2023tempose}
      & 1.7M & 79.4$\pm$1.4 & 72.7$\pm$0.9
      & 80.4$\pm$0.6 & 77.6$\pm$0.4 \\
    \midrule
    \multicolumn{6}{@{}l}{\emph{Shared transformer, trained from scratch}} \\
    RGB (CNN encoder)
      & 3.7M & 76.8$\pm$0.4 & 66.5$\pm$0.2
      & 69.3$\pm$0.1 & 63.0$\pm$1.0 \\
    2D detections
      & 1.8M & 79.7$\pm$0.8 & 72.5$\pm$1.9
      & \textbf{82.8}$\pm$0.4 & \textbf{80.2}$\pm$0.2 \\
    VIMO (3D)
      & 1.9M & 79.8$\pm$1.0 & 69.7$\pm$1.3
      & 79.9$\pm$0.2 & 75.8$\pm$0.3 \\
    Birdseye (3D)
      & 1.9M & \textbf{81.5}$\pm$0.4 & 74.8$\pm$0.7
      & 82.1$\pm$0.1 & 80.0$\pm$0.5 \\
    \bottomrule
  \end{tabular*}
\end{table}

%% file: Section4/3.video_qa.tex
\subsection{Video Question Answering}
\label{sec:exp-qa}

Beyond stroke classification, video question answering tests whether Birdseye's reconstruction supports more complex reasoning about a rally. The multiple-choice portion of FineBadminton's FBBench~\cite{he2025finebadminton} contains 2,413 four-option questions across twelve tasks covering counting, actions, positions, and tactical reasoning. Round count (T2, 83 questions) is excluded because it relies on scoreboard information that Birdseye does not reconstruct. The evaluation uses the remaining 2,330 questions and accuracy is scored directly from the selected option letter. The original FBBench protocol also rechecks answers with shuffled
options.

\begingroup
\raggedbottom
\setlength{\intextsep}{6pt}
\begin{figure}[H]
  \centering
  \includegraphics[width=\columnwidth]{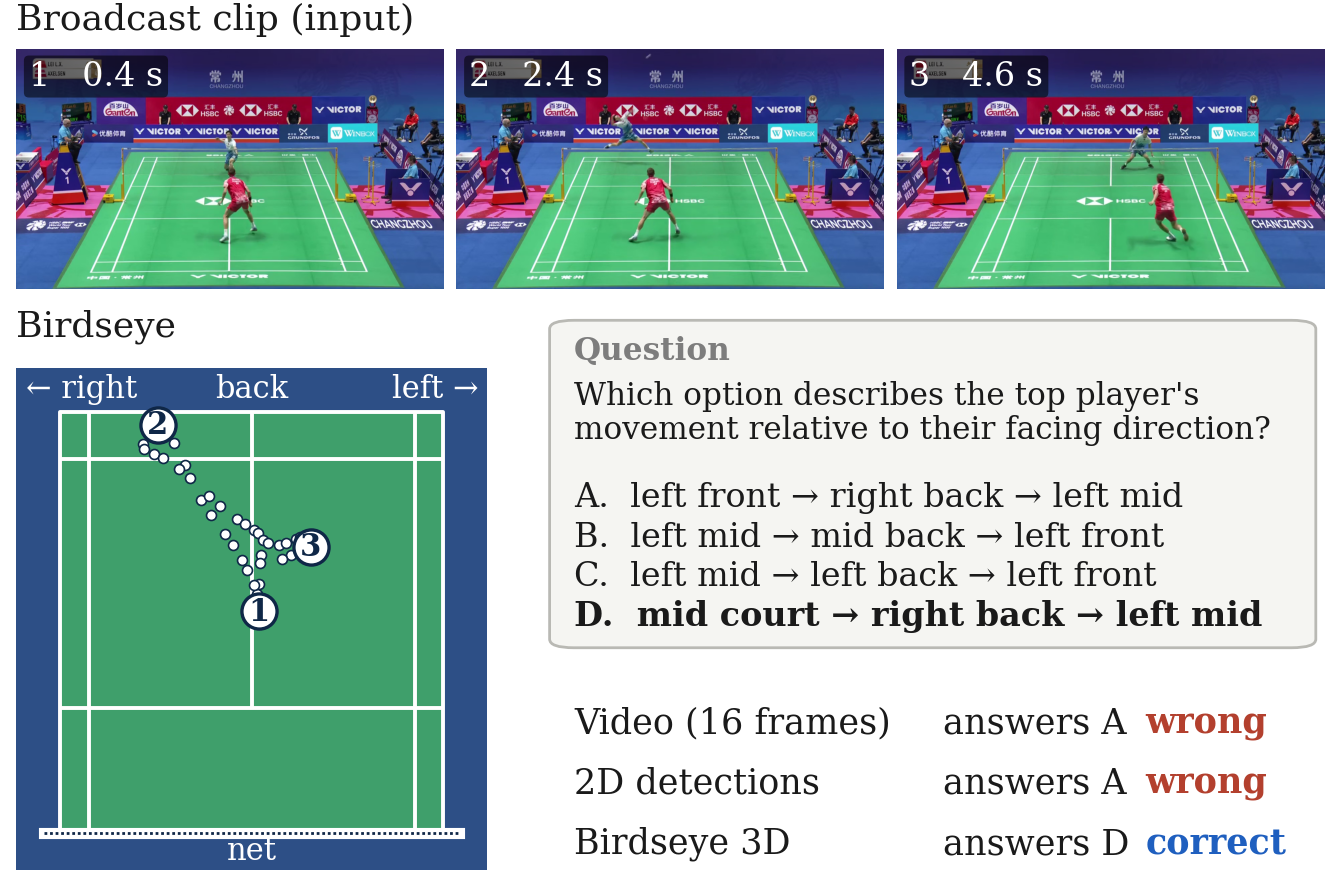}
  \caption{FBBench movement question about the top player (white shirt). Gemini 3.8 Flash selects the correct answer (D)
  with Birdseye coordinates supplied as text and selects A with either
  video or 2D detections.}
  \label{fig:qa_example}
\end{figure}
\endgroup

Four input variants are compared within each model. Qwen2.5-VL-3B, Qwen2.5-VL-7B~\cite{bai2025qwen25vl}, and Qwen3.5-9B~\cite{qwen35} are fine-tuned separately for each input on the same 11,000 training questions, while Gemini 3.8 Flash~\cite{gemini38} is evaluated zero-shot. \emph{None} provides only the question and options, while \emph{Video} adds the broadcast clip. The Qwen models receive video at 2\,fps (up to 64 frames, 448 pixels wide), and Gemini receives 16 evenly spaced frames. \emph{2D} describes each player's feet, head, and wrists from YOLOv8-pose, plus the shuttle from TrackNet, in image coordinates with one line per time step. \emph{Birdseye} uses the same text layout but in court coordinates (cm), with each player's pelvis, wrists, and racket head alongside the shuttle's 3D position.

Both text inputs are sampled at up to 5\,Hz and capped at 60 lines, with hit times left for the model to infer. The reconstructions come from the CCTV-trained student. Appendix~\ref{app:qa} reports per-task results and  question generation, prompts, and fine-tuning settings.

\input{Section4/tables/qa_table}

\paragraph{Results.}
Birdseye achieves the highest overall accuracy across input settings for every model except the 3B model, which Video input beats Birdseye by 1.7 percentage points (Table~\ref{tab:qa}). With Qwen2.5-VL-7B, it reaches 55.4\%, compared with 31.9\% for video and 39.2\% for 2D detections. With Qwen3.5-9B, it reaches 68.5\%, compared with 57.7\% for video and 47.6\% for 2D detections. In the zero-shot comparison, Gemini 3.8 Flash reaches 77.1\% with Birdseye, 68.7\% with video, and 62.8\% with 2D detections. Figure~\ref{fig:qa_example} illustrates a movement question that Gemini answers correctly with Birdseye. 

When each question is paired with the reconstruction of a different clip, accuracy falls to 33.1\% for Qwen2.5-VL-7B and 34.2\% for Gemini, so the gain depends on the clip-specific content.

%% file: Section4/tables/qa_table.tex
\begin{table}[H]
  \caption{Accuracy (\%) on the same 2,330 FBBench questions.
  All Qwen models are fine-tuned and Gemini is evaluated zero-shot.}
  \label{tab:qa}
  \centering
  \footnotesize
  \setlength{\tabcolsep}{3pt}
  \begin{tabular*}{\linewidth}{@{\extracolsep{\fill}}lcccc@{}}
    \toprule
    Model & None & Video & 2D & Birdseye \\
    \midrule
    Qwen2.5-VL-3B    & 26.2 & \textbf{34.3} & 31.4 & 32.6 \\
    Qwen2.5-VL-7B    & 26.6 & 31.9 & 39.2 & \textbf{55.4} \\
    Qwen3.5-9B       & 25.3 & 57.7 & 47.6 & \textbf{68.5} \\
    Gemini 3.8 Flash & 40.2 & 68.7 & 62.8 & \textbf{77.1} \\
    \bottomrule
  \end{tabular*}
\end{table}

%% file: Section4/4.ablation.tex
\subsection{Ablation}

The ablation measures how detection loss, shuttle loss, the teacher supervision and virtual-camera augmentation affect reconstruction. All variants use the same CCTV training rallies and optimization schedule. Removing teacher supervision also removes virtual cameras, which are generated from teacher labels. 

\input{Section4/tables/ablation_table}

\paragraph{Results.}
Table~\ref{tab:ablation} shows how the training components trade off reconstruction accuracy, smoothness, and transfer. On CCTV, whose camera setup matches training, removing the detection loss increases player, shuttle, and racket errors from 8.4, 23.2, and 21.0\,cm to 15.6, 32.4, and 26.7\,cm, respectively. On DroneData, removing it still increases player error, from 15.5 to 18.3\,cm, but reduces
shuttle error from 90.9 to 63.5\,cm and racket error from 25.6 to 23.0\,cm.

The physics loss has mixed effects on reconstruction error, but consistently reduces jitter. On DroneData, removing it nearly doubles shuttle jerk from 652 to 1261\,m/s$^3$ and more than doubles
body jerk from 178 to 374\,m/s$^3$. 

Teacher supervision and virtual cameras matter most for shuttle reconstruction and hit detection on DroneData. Removing virtual cameras alone increases shuttle error from 90.9 to 187.0\,cm and reduces hit recall from 0.70 to zero. With both teacher supervision and virtual cameras removed, shuttle error reaches 257.1\,cm and hit recall is 0.14. On CCTV, shuttle error changes by less than
1.5\,cm in either ablation.

%% file: Section4/tables/ablation_table.tex
\begin{table}[H]
\caption{Student ablations on CCTV and DroneData. Errors are in cm ($\pm$ half the 95\% bootstrap interval width), and median jerk is in m/s$^3$. H/ref is predicted hits per reference hit. CCTV uses teacher hit detections, and DroneData uses manual hit annotations. Removing teacher supervision also disables virtual cameras.}
  \label{tab:ablation}
  \centering
  \footnotesize
  \setlength{\tabcolsep}{2pt}
  \newcommand{\ablci}[2]{$#1\!\pm\!#2$}

  \textbf{(a) Reconstruction error}\par\smallskip
  \begin{tabular*}{\linewidth}{@{\extracolsep{\fill}}lcccccc@{}}
    \toprule
    & \multicolumn{3}{c}{CCTV} & \multicolumn{3}{c}{DroneData} \\
    \cmidrule(lr){2-4}\cmidrule(lr){5-7}
    Student & Player & Shuttle & Racket & Player & Shuttle & Racket \\
    \midrule
    Full
      & \ablci{8.4}{0.1} & \ablci{23.2}{1.2} & \ablci{21.0}{0.4}
      & \ablci{15.5}{0.4} & \ablci{90.9}{5.3} & \ablci{25.6}{0.7} \\
    No teacher
      & \ablci{7.8}{0.1} & \ablci{22.2}{0.9} & \ablci{22.3}{0.4}
      & \ablci{17.6}{0.3} & \ablci{257.1}{8.5} & \ablci{34.2}{0.7} \\
    No detection
      & \ablci{15.6}{0.3} & \ablci{32.4}{1.6} & \ablci{26.7}{0.5}
      & \ablci{18.3}{0.4} & \ablci{63.5}{3.4} & \ablci{23.0}{0.5} \\
    No physics
      & \ablci{8.5}{0.1} & \ablci{22.5}{1.2} & \ablci{21.4}{0.5}
      & \ablci{15.8}{0.5} & \ablci{101.7}{5.9} & \ablci{23.3}{0.4} \\
    \midrule
    No virt.\ cams
      & \ablci{7.9}{0.1} & \ablci{21.9}{1.0} & \ablci{21.0}{0.4}
      & \ablci{15.7}{0.2} & \ablci{187.0}{8.8} & \ablci{30.0}{0.8} \\
    \bottomrule
  \end{tabular*}\par\medskip

  \textbf{(b) Smoothness and hit detection}\par\smallskip
  \begin{tabular*}{\linewidth}{@{\extracolsep{\fill}}lcccccccc@{}}
    \toprule
    & \multicolumn{4}{c}{CCTV} & \multicolumn{4}{c}{DroneData} \\
    \cmidrule(lr){2-5}\cmidrule(lr){6-9}
    & \multicolumn{2}{c}{Jerk} & \multicolumn{2}{c}{Hits}
    & \multicolumn{2}{c}{Jerk} & \multicolumn{2}{c}{Hits} \\
    \cmidrule(lr){2-3}\cmidrule(lr){4-5}
    \cmidrule(lr){6-7}\cmidrule(lr){8-9}
    Student & Shut. & Body & Rec. & H/ref
            & Shut. & Body & Rec. & H/ref \\
    \midrule
    Full           & 463  & 145 & 0.91 & 1.07 & 652  & 178 & 0.70 & 0.90 \\
    No teacher     & 1132 & 172 & 0.83 & 1.49 & 1278 & 225 & 0.14 & 0.23 \\
    No detection   & 283  & 96  & 0.94 & 1.08 & 314  & 108 & 0.83 & 1.02 \\
    No physics     & 763  & 324 & 0.93 & 1.12 & 1261 & 374 & 0.79 & 1.02 \\
    \midrule
    No virt.\ cams & 482  & 155 & 0.91 & 1.04 & 1000 & 199 & 0.00 & 0.00 \\
    \bottomrule
  \end{tabular*}
\end{table}

%% file: 5.conclusion.tex
\section{Limitations}

\paragraph{Generalization beyond CCTV.} Virtual camera augmentation varies the training viewpoint, but the CCTV-trained student still has higher shuttle error on DroneData (90.9\,cm) than on held-out CCTV matches (23.2\,cm). DroneData differs in camera viewpoint, venue, and playing conditions, with mostly amateur play. Label-free fine-tuning on five separate DroneData matches reduces the shuttle error to 36.4\,cm, still higher than on CCTV.

\paragraph{Dependence on 2D detections.}
Birdseye uses temporal context, but its inputs still depend on the availability and accuracy of the underlying detections at the given frame. In doubles, one player can block another from the broadcast camera. And sustained occlusion can leave the student with too little evidence to reconstruct the obscured player reliably.

\paragraph{Racket pose and evaluation.}
Birdseye predicts the racket head position and shaft direction, leaving the rotation of the racket face about the shaft undetermined. The racket metric checks the predicted center against the viewing ray through a detected box center, providing a coarse measure of position. More generally, the held-out-view metrics measure cross-view consistency, with depth along the reference ray remaining ambiguous.

\section{Conclusion}
Birdseye reconstructs full badminton rallies from one calibrated broadcast view by learning from a four-view teacher. Once 2D detections are available, the 6.6M-parameter student reconstructs one minute of CCTV video in about 2\,s. Its player and shuttle estimates agree more closely with held-out views than the corresponding baselines. The ablations show that virtual cameras are particularly important for shuttle reconstruction and hit detection on DroneData, while the physics loss reduces jitter in both player and shuttle trajectories. The reconstructed coordinates preserve cues for stroke classification and improve question-answering accuracy over video and 2D detections for three of the four evaluated models. Extending the approach to more venues and racket sports is a direction for future work.

%% file: Appendix/implementation_details.tex
\section{Implementation Details}

\input{Appendix/id/physics_fit}
\input{Appendix/id/loss_weights}

%% file: Appendix/id/physics_fit.tex
\subsection{Teacher Physics Fits}
\label{app:physics-fit}

\paragraph{Body fit.}
Although triangulation initializes each player's pelvis trajectory $\mathbf{r}=\{\mathbf{r}_t\}_t$. The teacher optimizes this trajectory while holding VIMO's joint offsets $\mathbf{q}_{t,j}$ fixed at each frame. The court position of joint $j$ is $\mathbf{r}_t+\mathbf{q}_{t,j}$, and its YOLOv8 detection in camera $c$ is $\mathbf{k}_{c,t,j}$. The teacher optimizes correct placement and reduces jitter by minimizing: 
\begin{equation}
\begin{aligned}
  E_{\text{body}}(\mathbf{r}) = {}&
  \sum_t \left\lVert
    \frac{\mathbf{r}_t-\mathbf{r}^{\text{VIMO}}_t}
         {\boldsymbol{\sigma}_{\text{prior}}}
  \right\rVert^2 + \sum_{c,t,j}
  \rho\!\left(
    \frac{\lVert\Pi_c(\mathbf{r}_t+\mathbf{q}_{t,j})
          -\mathbf{k}_{c,t,j}\rVert}{\sigma_c}
  \right) \\
  &+ \sum_{t,\,f\in\text{down}}
    \left(\frac{z_{t,f}-z_{\text{floor}}}
               {\sigma_{\text{foot}}}\right)^2
  + \sum_t \left\lVert
    \frac{\ddot{\mathbf{r}}_t}{\sigma_a}
  \right\rVert^2 .
\end{aligned}
\label{eq:teacher-body}
\end{equation}
The first term regularizes the fitted pelvis toward VIMO's estimate, with prior scales of 1\,m along each horizontal axis and 2\,m vertically. The second term uses available detections and a soft-$\ell_1$ penalty $\rho$, with $\sigma_c=4$\,px for the fixed cameras and 12\,px for the close-ups. The third term penalizes errors in planted-foot height with $\sigma_{\text{foot}}=3$\,cm. And the fourth penalizes pelvis acceleration with
$\sigma_a=5$\,cm/frame$^2$, where $\ddot{\mathbf{r}}_t=\mathbf{r}_{t+1}-2\mathbf{r}_t+\mathbf{r}_{t-1}$ in frame units.

\paragraph{Shuttle fit.}
First, the detected hits divide the rally into $N$ flights. Flight $i$ starts at time $t_i$ from contact point $\mathbf{c}_i$ with launch velocity $\mathbf{u}_i$. Its position $\mathbf{s}$ and velocity $\mathbf{v}$ follow gravity and quadratic drag.
\begin{equation}
  \dot{\mathbf{s}}=\mathbf{v},\qquad
  \dot{\mathbf{v}}=\mathbf{g}-k\lVert\mathbf{v}\rVert\mathbf{v},
  \qquad k=\lVert\mathbf{g}\rVert/v_\infty^2,
  \label{eq:flight}
\end{equation}
where $v_\infty=6.4$\,m/s is the terminal speed. 

Let $\mathbf{x}_i(t)=\Phi(\mathbf{c}_i,\mathbf{u}_i,t-t_i)$ denote the resulting trajectory and $z_i(t)$ its height and $\mathcal{D}_i$ contain the camera--time pairs with shuttle detections $\mathbf{d}_{c,t}$ in flight $i$. The teacher jointly optimizes all contact points and launch velocities by minimizing:
\begin{equation}
\begin{aligned}
  E_{\text{shot}} = {}&
  \sum_i\sum_{(c,t)\in\mathcal{D}_i}
  \rho\!\left(
    \frac{\lVert\Pi_c(\mathbf{x}_i(t))-\mathbf{d}_{c,t}\rVert}
         {\sigma_c}
  \right) \\
  &+ \sum_{i=1}^{N-1}
  \frac{\lVert\mathbf{x}_i(t_{i+1})-\mathbf{c}_{i+1}\rVert^2}
       {\sigma_{\text{land}}^2}+ \sum_i
  \frac{\operatorname{dist}\!\left(
    \lVert\mathbf{c}_i-\mathbf{w}_i\rVert,[r_{\min},r_{\max}]
  \right)^2}{\sigma_{\text{reach}}^2} \\
  &+ \sum_i\sum_{t\in\mathcal{N}_i}
  \frac{[z_{\text{net}}-z_i(t)]_+^2}{\sigma_{\text{net}}^2} + \sum_i\sum_{t\in\mathcal{T}_i}
  \frac{[z_{\text{floor}}-z_i(t)]_+^2}{\sigma_{\text{floor}}^2}.
\end{aligned}
\label{eq:teacher-shot}
\end{equation}
 The first term penalizes shuttle reprojection errors, with $\sigma_c=4$\,px for fixed cameras and 15\,px for close-ups. The second term encourages consecutive flights to meet at the same point at each hit, with $\sigma_{\text{land}}=3$\,cm The third penalizes contacts outside the reach interval $[r_{\min},r_{\max}]=[0.42,0.62]$\,m from the hitter's fitted wrist $\mathbf{w}_i$. The final two terms penalize crossings below the net at times $\mathcal{N}_i$ and positions below the floor at sampled times $\mathcal{T}_i$, where $[x]_+=\max(x,0)$. 

\paragraph{Racket fit.}
The teacher assigns the racket hand once per rally based on which
wrist is closest to the matched racket boxes. The racket is modeled
as a rigid stick with a grip 7\,cm past the wrist and a head 0.47\,m
from the grip along the unit direction $\mathbf{u}_t$. For each
player, robust least squares fits the direction sequence to the
YOLOv8 racket boxes in the available views, with a temporal
smoothness penalty. When the racket is occluded in all views,
the fit favors the forearm direction. At detected hits, it also
encourages the racket head to meet the fitted shuttle position.

%% file: Appendix/id/loss_weights.tex
\subsection{Loss Weights}
\label{app:loss}

\begin{table}[H]
  \caption{Weights of the student's loss (Eqs.~\ref{eq:loss-det}--\ref{eq:loss-teach}).}
  \label{tab:loss-weights}
  \centering
  \footnotesize
  \begin{tabular}{@{}llr@{}}
    \toprule
    group & term & weight \\
    \midrule
    detections & joints on keypoints (Huber, $\delta$ = 5\,px) & 1 \\
     & shuttle on broadcast detection, $\lambda_s$ & 1 \\
     & shuttle on side-camera detection, $\lambda_{\text{side}}$ & 0.05 \\
     & racket head on a racket box, $\lambda_r$ & 0.1 \\
     & side-view joints and racket boxes (vs.\ broadcast) & 0.2 \\
    \midrule
    physics & flight dynamics, $\lambda_{\text{dyn}}$ & 1 \\
     & position--velocity consistency, $\lambda_{\text{kin}}$ & 10 \\
     & hit sparsity, $\lambda_h$ & 1 \\
     & shuttle and bodies above the floor, $\lambda_{\text{sf}}, \lambda_{\text{floor}}$ & 50 \\
     & pelvis support (foot on ground), $\lambda_{\text{sup}}$ & 0.5 \\
     & racket direction smoothness, $\lambda_{\text{rk}}$ & 0.01 \\
     & joint acceleration, $\lambda_{\text{eff}}$ & 0.2 \\
    \midrule
    teacher & shuttle position, $\lambda_T$ & 10 \\
     & shuttle first and second differences, $\lambda_{\Delta}$ & 3000 \\
     & body, $\lambda_J$ & 20 \\
     & racket direction, $\lambda_u$ & 100 \\
     & hit times (BCE, positive weight 10), $\lambda_{\text{hit}}$ & 5 \\
     & racket contact at teacher hits, $\lambda_c$ & 20 \\
    \bottomrule
  \end{tabular}
\end{table}

The large $\lambda_{\Delta}$ offsets the scale of frame-to-frame differences, which are a few centimetres.

%% file: Appendix/qa.tex
\section{Video Question Answering Details}
\label{app:qa}

\subsection{Per-Task FBBench Results}

Table~\ref{tab:qa_full} reports accuracy for each FBBench task. The tasks fall into four groups.

\paragraph{Count.} Hitting count (T1) asks how many times one or both players hit the shuttle in the clip. Round count (T2) asks for the rally number from the scoreboard and is excluded from our evaluation. Detailed hitting count (T3) asks how many hits of a given stroke type occur.

\paragraph{Action.} Action prediction (T4) asks which stroke will be played next, action localization (T5) asks where in the clip a given stroke occurs, and action classification (T6) asks which stroke the last hit was.

\paragraph{Position.} Moving recognition (T7) asks for the sequence of court areas a player moves through, hitting localization (T8) asks for the court area of the last hit, and hitting prediction (T9) asks where the next shot will land.

\paragraph{Cognition.} Hitting comment (T10) and round comment (T11) ask for the best description of the last hit and of the rally, and pointer recognition (T12) asks why the point was won or lost.

\label{app:qa-results}

\begin{table*}[t]
\caption{Multiple-choice accuracy (\%) on FBBench~\cite{he2025finebadminton}
(chance 25\%). Published results use all 2,413 questions. Ours exclude
round counting (T2), leaving 2,330. T1--T12 follow FBBench task order.
$^\dagger$ FineBadminton results at 2\,fps. S denotes hit-centric
keyframe selection and C denotes coordinate-guided condensation.
Models marked ``+ S + C'' were fine-tuned on about 60K QA pairs.}
  \label{tab:qa_full}
  \centering
  \footnotesize
  \setlength{\tabcolsep}{2.5pt}
  \resizebox{\textwidth}{!}{%
  \begin{tabular}{@{}llcccccccccccccc@{}}
    \toprule
    & & \multicolumn{3}{c}{Count} & \multicolumn{3}{c}{Action} & \multicolumn{3}{c}{Position} & \multicolumn{3}{c}{Cognition} & & \\
    \cmidrule(lr){3-5}\cmidrule(lr){6-8}\cmidrule(lr){9-11}\cmidrule(lr){12-14}
    model & input & T1 & T2 & T3 & T4 & T5 & T6 & T7 & T8 & T9 & T10 & T11 & T12 & & overall \\
    \midrule
    \multicolumn{16}{@{}l}{\emph{reported in FineBadminton$^\dagger$}} \\
    Gemini 2.5 Pro & video & 34.5 & 39.8 & 26.2 & 26.8 & 35.0 & 22.0 & 27.0 & 31.5 & 22.5 & 49.6 & 45.6 & 62.0 & & 36.1 \\
    Gemini 2.5 Pro + S & video & 39.5 & 33.7 & 26.9 & 27.2 & 35.5 & 27.0 & 29.0 & 35.0 & 26.5 & 52.4 & 46.8 & 67.2 & & 38.6 \\
    Doubao 1.5 Pro & video & 35.5 & 27.7 & 34.6 & 22.0 & 25.0 & 18.0 & 20.0 & 30.5 & 26.0 & 53.2 & 44.8 & 53.2 & & 33.6 \\
    Doubao 1.5 Pro + S & video & 35.5 & 36.1 & 36.9 & 22.4 & 28.5 & 19.5 & 24.0 & 34.0 & 22.5 & 52.0 & 48.4 & 57.2 & & 35.5 \\
    GPT-4.1 & video & 23.5 & 14.5 & 30.8 & 30.4 & 27.5 & 30.0 & 20.0 & 15.0 & 24.0 & 44.0 & 39.2 & 51.2 & & 30.8 \\
    GPT-4.1 + S & video & 23.0 & 20.5 & 31.5 & 28.0 & 30.5 & 32.0 & 22.0 & 19.5 & 24.5 & 44.8 & 40.0 & 55.2 & & 32.4 \\
    Qwen2.5-VL-7B & video & 24.0 & 22.9 & 23.1 & 20.0 & 19.5 & 16.5 & 26.0 & 20.5 & 20.5 & 24.0 & 24.8 & 32.8 & & 23.1 \\
    Qwen2.5-VL-7B + S + C & video & 35.0 & 28.9 & 27.7 & 36.8 & 22.0 & 43.5 & 28.0 & 27.5 & 49.0 & 68.0 & 56.8 & 56.4 & & 42.1 \\
    VideoLLaMA3-7B & video & 21.0 & 12.0 & 15.4 & 6.8 & 22.0 & 12.0 & 15.0 & 10.0 & 6.0 & 18.0 & 22.0 & 16.0 & & 14.9 \\
    VideoLLaMA3-7B + S + C & video & 26.0 & 28.9 & 19.2 & 34.0 & 27.0 & 40.0 & 20.0 & 34.0 & 48.0 & 66.0 & 52.0 & 54.0 & & 39.5 \\
    \midrule
    \multicolumn{16}{@{}l}{\emph{fine-tuned on our 11,000 questions (ours); 2,330 questions without T2}} \\
    Qwen2.5-VL-3B & none & 24.0 & -- & 35.4 & 24.8 & 26.0 & 27.5 & 23.5 & 23.0 & 27.5 & 25.2 & 28.8 & 25.6 & & 26.2 \\
    Qwen2.5-VL-3B & video & 62.5 & -- & 51.5 & 24.0 & 25.0 & 28.0 & 25.5 & 26.0 & 15.5 & 38.8 & 44.0 & 40.0 & & 34.3 \\
    Qwen2.5-VL-3B & 2D & 53.5 & -- & 40.0 & 20.0 & 34.5 & 26.5 & 21.0 & 17.0 & 21.5 & 24.4 & 40.4 & 48.0 & & 31.4 \\
    Qwen2.5-VL-3B & \textbf{Birdseye} & 51.5 & -- & 49.2 & 24.8 & 28.0 & 33.0 & 21.0 & 18.5 & 19.0 & 30.0 & 38.0 & 48.4 & & 32.6 \\
    Qwen2.5-VL-7B & none & 25.0 & -- & 59.2 & 25.6 & 27.0 & 24.5 & 23.5 & 17.5 & 21.5 & 22.0 & 28.4 & 30.0 & & 26.6 \\
    Qwen2.5-VL-7B & video & 53.0 & -- & 35.4 & 25.2 & 27.5 & 28.0 & 30.5 & 46.0 & 22.0 & 18.0 & 34.8 & 35.2 & & 31.9 \\
    Qwen2.5-VL-7B & 2D & 72.0 & -- & 37.7 & 23.2 & 29.0 & 37.0 & 24.5 & 44.0 & 59.5 & 27.2 & 35.6 & 46.8 & & 39.2 \\
    Qwen2.5-VL-7B & \textbf{Birdseye} & 74.5 & -- & 41.5 & 56.0 & 28.0 & 60.0 & 50.5 & 73.5 & 67.5 & 43.2 & 56.0 & 56.0 & & 55.4 \\
    Qwen3.5-9B & none & 21.5 & -- & 29.2 & 23.2 & 26.0 & 29.5 & 25.0 & 24.5 & 19.5 & 28.4 & 25.6 & 26.8 & & 25.3 \\
    Qwen3.5-9B & video & 77.0 & -- & 50.8 & 27.6 & 50.5 & 48.5 & 77.5 & 71.5 & 54.0 & 53.2 & 60.4 & 66.8 & & 57.7 \\
    Qwen3.5-9B & 2D & 74.5 & -- & 50.0 & 26.4 & 30.5 & 34.5 & 67.5 & 44.0 & 44.5 & 64.8 & 39.6 & 50.8 & & 47.6 \\
    Qwen3.5-9B & \textbf{Birdseye} & 77.5 & -- & 51.5 & 47.2 & 44.5 & 72.5 & 95.5 & 96.0 & 53.5 & 72.4 & 67.6 & 72.4 & & \textbf{68.5} \\
    \midrule
    \multicolumn{16}{@{}l}{\emph{zero-shot, no QA training; 2,330 questions without T2}} \\
    Gemini 3.8 Flash & none & 38.5 & -- & 43.1 & 22.9 & 46.0 & 20.1 & 29.6 & 14.5 & 20.0 & 50.0 & 70.7 & 73.5 & & 40.2 \\
    Gemini 3.8 Flash & video (16 frames) & 65.0 & -- & 46.2 & 38.0 & 64.5 & 61.5 & 78.0 & 83.5 & 63.5 & 83.6 & 80.4 & 81.6 & & 68.7 \\
    Gemini 3.8 Flash & 2D & 55.5 & -- & 41.5 & 41.6 & 46.5 & 50.0 & 82.0 & 88.5 & 49.5 & 81.2 & 66.8 & 76.4 & & 62.8 \\
    Gemini 3.8 Flash & Birdseye & 86.5 & -- & 59.2 & 44.4 & 70.5 & 74.0 & 94.5 & 96.0 & 71.5 & 92.0 & 76.8 & 80.4 & & 77.1 \\
    \bottomrule
  \end{tabular}}
\end{table*}

\paragraph{Results.} The Birdseye input helps most on the position tasks:
Qwen3.5-9B and Gemini 3.8 Flash both exceed 94\% on moving recognition and
reach 96.0\% on hitting localization. Action classification improves by 23 to
38 points over 2D detections for every model. The gains are smaller elsewhere.
Action prediction stays below 60\% for all models, action localization remains
weak for the fine-tuned Qwen models, and Gemini scores slightly higher with
video on round comment and pointer recognition.

\subsection{Training Question Generation}
\label{app:qa-data}

FBBench~\cite{he2025finebadminton} provides a test benchmark. Training
questions are generated from the released FineBadminton-20K annotations
using one template per evaluated FBBench task. The associated annotation
supplies the correct answer, and three distractors are sampled from
alternative values of the same field. For example, when the top player's
last hit is annotated as a net shot, the template asks ``What stroke does
the top player play with their last hit in the clip?'', with three other
strokes as distractors. Table~\ref{tab:qa-data} lists the fields and
distractor sources.

The question-generation script uses a fixed seed and reads only the
released FineBadminton-20K annotations. Stroke names follow the
annotations, with ``kill'' renamed ``smash'' to match FBBench.

\begin{table}[H]
  \caption{Training question types. Each type has 1,000 training questions
  and 100 validation questions.}
  \label{tab:qa-data}
  \centering
  \footnotesize
  \setlength{\tabcolsep}{4pt}
  \resizebox{\linewidth}{!}{%
  \begin{tabular}{@{}lll@{}}
    \toprule
    FBBench task & Correct option & Distractor source \\
    \midrule
    Action classification & Stroke of the last hit & Other strokes \\
    Action prediction & Stroke of the next hit & Other strokes \\
    Action grounding & Position of the only hit of a given stroke & Other hits of the clip \\
    Hitting localization & Court area of the last hit & Other areas \\
    Landing prediction & Court area of the next hit & Other areas \\
    Moving recognition & A player's court areas over 3--6 hits & Area sequences from other rallies \\
    Hitting count & Number of hits by one or both players & Counts from other questions \\
    Detailed hitting count & Number of hits of one stroke & Counts from other questions \\
    Hitting comment & Comment on the last hit & Comments from other rallies \\
    Round comment & Comment on the rally & Comments from other rallies \\
    Pointer recognition & Reason the point was won or lost & Reasons from other rallies \\
    \bottomrule
  \end{tabular}}
\end{table}

\paragraph{Clip and option construction.}
The templates omit serves. Windows start up to three hits before the
last hit and end just before the next contact, or halfway to that
contact for questions about the next hit. Each rally contributes at
most three questions per type. Stroke, area, and count answers are
balanced as far as the annotations allow, and correct option letters
are uniformly distributed. In hit-comment distractors, ``top'' and
``bottom'' are swapped as needed so that every option refers to the
same player. Round count is excluded because the annotations cover
only selected rallies from each match.

\paragraph{Match split.}
The 20 source videos identified by the release as contributing to
FBBench are excluded. The remaining 48 matches are checked against
all 2,413 FBBench clips using player names from readable scoreboards
and image similarity. This check found no overlapping matches.
Two of the 48 videos are copies of the same broadcast, so one copy
is removed. The remaining 47 matches are split into 42 training
matches (11,000 questions, 1,190 rallies) and five validation matches
(1,100 questions, 157 rallies).

\paragraph{Question-only checks.}
A rule that selects the option text most often correct in training
scores 26.2\% on the generated validation questions and 28.1\% on
the eleven evaluated FBBench tasks, with 25\% chance accuracy.
In all 400 FBBench hitting-localization and landing-prediction
questions, the correct answer determines the set of four options.
The generated questions sample distractors from alternative values
of the same field. The question-only model measures how much can be
answered from the question and options alone.

\paragraph{Annotation checks.}
An automated check confirmed that the stroke, court-area, and hit-count
answers match their source annotations. The generation script and
questions will be released.

\subsection{Prompts and Input Formatting}
\label{app:prompts}

Each input uses a system prompt followed by a user message containing
the clip input, question, and answer options. The \emph{None} variant
contains the question and options alone. The question is formatted as
follows:
\begin{quote}\small\ttfamily
Question: <question>\\
Options:\\
A. <option>\\
B. <option>\\
C. <option>\\
D. <option>\\
Answer with the letter only.
\end{quote}
The fine-tuned Qwen models use this system prompt:
\begin{quote}\small\ttfamily
You answer multiple-choice questions about a badminton video clip from a
broadcast camera. 'top' is the player at the top of the screen (far side),
'bottom' the player at the bottom (near side). Reply with the letter of the
correct option only.
\end{quote}
Gemini 3.8 Flash uses the following system prompt:
\begin{quote}\small\ttfamily
You answer multiple-choice questions about one badminton rally. 'top' is the
player at the top of the broadcast picture (far side of the net), 'bottom'
the player at the bottom. Reply with the letter of the best option only.
\end{quote}

\paragraph{Video.}
The Qwen models receive video at 2\,fps and 448 pixels wide, with at most
64 frames evenly sampled for longer clips. Gemini receives 16 evenly
spaced images at 512 pixels wide. For questions about a time window
within a clip, the Qwen models receive that window for every input
type. Gemini's text inputs cover the specified window, while its
video frames span the full clip.

\paragraph{2D.}
The text begins with this legend:
\begin{quote}\small\ttfamily
2D TRACKS (image coordinates 0-1000, x to the right, y downwards). One line
per time step: t=seconds | top: f=feet h=head lw/rw=left/right wrist |
bottom: same | s=shuttle. '-' = not detected.
\end{quote}
An example line is:
\begin{quote}\small\ttfamily
t=0.2 | top: f=559,431 h=560,309 lw=581,342 rw=540,351 | bottom: f=486,674
h=- lw=473,530 rw=504,506 | s=-
\end{quote}

\paragraph{Birdseye.}
The text begins with this legend:
\begin{quote}\small\ttfamily
3D RECONSTRUCTION (court coordinates in cm: x across the court 0-610, y along
it 0-1340 from the bottom player's baseline, net at y=670, z up). One line
per time step: t=seconds | top: p=pelvis x,y lw/rw=left/right wrist x,y,z
r=racket head x,y,z | bottom: same | s=shuttle x,y,z. '-' = player not seen.
\end{quote}
The corresponding Birdseye line for the same frame is:
\begin{quote}\small\ttfamily
t=0.2 | top: p=399,1054 lw=431,1017,99 rw=365,1008,99 r=376,973,110 |
bottom: p=286,352 lw=274,389,102 rw=307,391,119 r=273,382,105 |
s=301,471,103
\end{quote}
At this frame, the 2D shuttle detection is missing, while Birdseye places
the shuttle 1.03\,m above the court on the bottom player's side. Both
text inputs are sampled at 5\,Hz, with a lower rate for clips that would
exceed 60 lines. The model infers hit times from the input.

\subsection{Fine-Tuning and Inference Settings}
\label{app:qa-finetune}

LoRA adapters (rank 16, $\alpha=32$, dropout 0.05) are applied to
the attention and MLP projections of each Qwen language model.
The vision encoder is frozen. Each input variant is fine-tuned
separately on the same 11,000 questions for one epoch using AdamW
with a learning rate of $10^{-4}$, zero weight decay, 5\% linear
warm-up, and cosine decay. Training uses 16 questions per update,
gradient clipping at norm 1, and gradient checkpointing. Each run
uses one NVIDIA H100 or L40S GPU. Qwen3.5-9B is run with thinking
disabled.

The loss is cross-entropy over the four option letters at the
answer position. At inference, the Qwen models select the most
likely letter. Gemini 3.8 Flash is queried via OpenRouter with
low reasoning effort and an output limit of 6,000 tokens. The
first option letter in the reply is scored, and replies without
one count as incorrect.